\documentclass[10pt,letterpaper]{article}

\usepackage[OT1]{fontenc}
\usepackage[margin=.66in,top=.65in,bottom=.68in]{geometry}
\usepackage{times}
\usepackage[numbers,sort&compress]{natbib}
\usepackage{tcolorbox}
\usepackage[compact]{titlesec}
\date{}
\usepackage{wrapfig}
\usepackage{ragged2e}
\usepackage{graphicx}
\usepackage{float}
\usepackage{booktabs}
\usepackage{multirow}
\usepackage{amsmath,amssymb}
\usepackage{xspace}
\usepackage{xcolor,colortbl,tabularx}
\definecolor{resultblue}{HTML}{EEE8F5}
\definecolor{groupgray}{HTML}{F1F3F5}
\usepackage{array}
\usepackage[font=small,labelfont=bf,labelsep=period]{caption}
\usepackage{subcaption}
\usepackage{microtype}

\newcommand{\ours}{S$^2$Mem\xspace}
\newcommand{\mpe}{MPE\xspace}
\newcommand{\nfk}{NFK\xspace}

\newcommand{\ok}{\ensuremath{\checkmark}}
\newcommand{\no}{\ensuremath{\times}}

\newcommand{\pp}{\,pp\xspace}
\newcommand{\Lfm}{\mathcal{L}_{\text{FM}}}
\newcommand{\Lwrite}{\mathcal{L}_{\text{write}}}
\newcommand{\Levent}{\mathcal{L}_{\text{event}}}

\usepackage{amsthm}
\theoremstyle{plain}

\newcommand{\taskhead}[1]{{\fontsize{8}{9}\selectfont\shortstack{#1}}}

\newcommand{\robotwintask}[2]{\taskhead{#1\\#2}}

\newcommand{\bestnumber}[1]{\textbf{#1}}

\definecolor{headergray}{HTML}{EFF5FB}
\definecolor{projectpurple}{HTML}{674299}
\usepackage[pagebackref,breaklinks,colorlinks,allcolors=projectpurple]{hyperref}
\usepackage{accsupp}
\hypersetup{
    unicode=true,
    pdftitle={S²Mem: From Sparse Cues to Decision-Relevant Memory in Vision-Language-Action Models},
    pdfauthor={Jiahang Bai, Leyang Wang, Zixuan Huang, Wenxuan Guo, Xutao Sun, Kaixi Ying, Xiaowen Qin, Ze Chen, Erjin Zhou, Yixing Gao},
    pdfsubject={Memory-augmented vision-language-action policies for long-horizon robotic manipulation},
    pdfkeywords={Vision-Language-Action Models, Long-Horizon Robotic Manipulation, Visual Memory, Temporal Reasoning, Memory-Augmented Learning},
    pdflang={en-US}
}
\newcommand{\accessibleprojectlogo}{%
    \BeginAccSupp{method=hex,unicode,ActualText=005300B2004D0065006D,space}%
    \includegraphics[height=21pt]{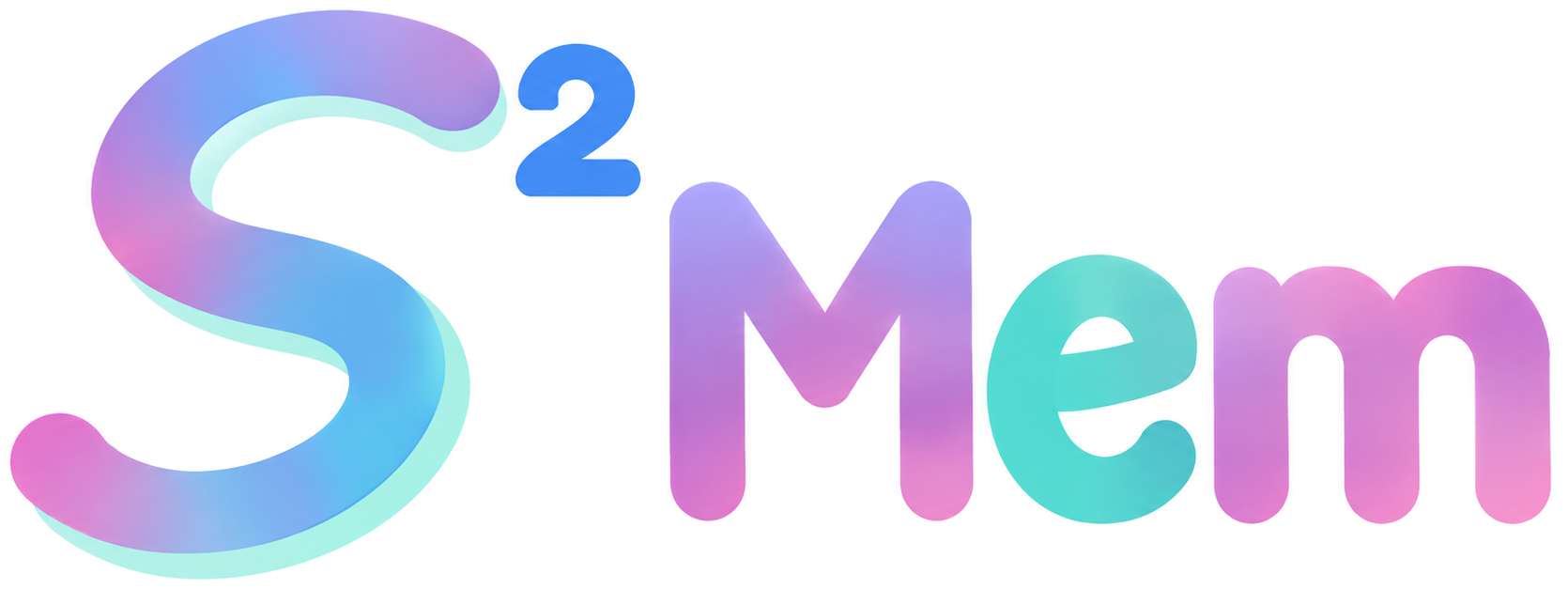}%
    \EndAccSupp{}%
}

\usepackage[capitalize]{cleveref}
\newcommand{\projecturl}{https://jiahangbai.github.io/S2Mem/}
\newcommand{\projectlink}[1]{\href{\projecturl}{\textcolor{projectpurple}{#1}}}

\title{\ours{}: From Sparse Cues to Decision-Relevant Memory in Vision-Language-Action Models}
\ifdefined\iflatexml
\author{}
\date{Jiahang~Bai\textsuperscript{1,2,*}, Leyang~Wang\textsuperscript{2,3,*}, Zixuan~Huang\textsuperscript{2,4,*}, Wenxuan~Guo\textsuperscript{2,5,*}, Xutao~Sun\textsuperscript{1}, Kaixi~Ying\textsuperscript{1}, Xiaowen~Qin\textsuperscript{1}, Ze~Chen\textsuperscript{2}, Erjin~Zhou\textsuperscript{2}, Yixing~Gao\textsuperscript{1,†}\\
\textsuperscript{1}~School of Artificial Intelligence, Jilin University; \textsuperscript{2}~Dexmal;
\textsuperscript{3}~University of Science and Technology of China; \textsuperscript{4}~City University of Hong Kong;
\textsuperscript{5}~Tsinghua University.\\
* Work done during internships at Dexmal.\quad † Corresponding author.}
\else
\author{%
Jiahang Bai\textsuperscript{1,2,\ensuremath{*}}\quad
Leyang Wang\textsuperscript{2,3,\ensuremath{*}}\quad
Zixuan Huang\textsuperscript{2,4,\ensuremath{*}}\quad
Wenxuan Guo\textsuperscript{2,5,\ensuremath{*}}\quad
Xutao Sun\textsuperscript{1}\\[2pt]
Kaixi Ying\textsuperscript{1}\quad
Xiaowen Qin\textsuperscript{1}\quad
Ze Chen\textsuperscript{2}\quad
Erjin Zhou\textsuperscript{2}\quad
Yixing Gao\textsuperscript{1,\ensuremath{\dagger}}\\[4pt]
\normalfont\sffamily\footnotesize \textsuperscript{1}School of Artificial Intelligence, Jilin University\quad
\textsuperscript{2}Dexmal\quad
\textsuperscript{3}University of Science and Technology of China\\[2pt]
\normalfont\footnotesize \textsuperscript{4}City University of Hong Kong\quad
\textsuperscript{5}Tsinghua University\\[3pt]
\normalfont\footnotesize\textsuperscript{*}Work done during internships at Dexmal.\quad
\textsuperscript{\ensuremath{\dagger}}Corresponding author.
}
\fi

\begin{document}
\raggedbottom
\ifdefined\iflatexml
\maketitle
\begin{abstract}
\small\justifying\noindent Memory-augmented Vision-Language-Action (VLA) models hold strong promise for long-horizon robotic manipulation, yet their effectiveness remains limited by dual sparsity: (1) \emph{decisive visual cues are fleeting during execution}, and (2) \emph{most demonstrated actions are predictable from the current view alone}, causing standard action fine-tuning to erode historical readout and action reliance. To tackle this dual-sparsity challenge, we propose \ours{}, a memory framework that enables VLA policies to retain, interpret, and actively act upon past visual evidence. Specifically, \ours{} addresses this challenge through three key designs: (1) \textbf{Multi-Scale Event Memory}, which combines a recent visual window, discrete cosine transform (DCT)-encoded proprioceptive history, and a dynamic keyframe bank to retain critical frames at eviction using visual cues and retrospective motion; (2) \textbf{Representation-Preserving Adaptation}, which constrains Vision-Language Model (VLM) updates via Low-Rank Adaptation (LoRA) while fully adapting the action expert to preserve historical readout without auxiliary visual question answering (VQA) or subtask text supervision; and (3) \textbf{Masked Past-Event Reconstruction}, which trains memory queries to recover frozen DINOv2 features of masked historical events to compensate for sparse action supervision. Among the compared methods, \ours{} achieves state-of-the-art performance, with success rates of \textbf{96.3\%} on RoboTwin-MeM, where it outperforms EventVLA by 21.1 percentage points (pp), as well as \textbf{85.3\%} on RMBench (+17.5 pp) and \textbf{80.9\%} across seven real-world settings on two bimanual platforms (+41.4 pp). Furthermore, counterfactual visual-history interventions yield 92.0\% target-switch accuracy, confirming closed-loop reliance on past visual evidence.
\par
\noindent\textbf{Project page:} \href{\projecturl}{jiahangbai.github.io/S2Mem/}\par
\par
\end{abstract}
\else
\begin{tcolorbox}[width=\linewidth,colback=headergray,colframe=headergray,boxrule=0pt,arc=3mm,left=14pt,right=14pt,top=11pt,bottom=10pt]
\raggedright\sffamily
{\fontsize{18}{20}\selectfont\bfseries
\raisebox{-.35pt}{\accessibleprojectlogo}\kern1pt: From Sparse Cues to Decision-Relevant\\
Memory in Vision-Language-Action Models\par}
\vspace{6pt}
\makeatletter{\small\bfseries\begin{tabular}{@{}l@{}}\@author\end{tabular}\par}\makeatother
\vspace{9pt}
\sffamily\small\justifying\noindent Memory-augmented Vision-Language-Action (VLA) models hold strong promise for long-horizon robotic manipulation, yet their effectiveness remains limited by dual sparsity: (1) \emph{decisive visual cues are fleeting during execution}, and (2) \emph{most demonstrated actions are predictable from the current view alone}, causing standard action fine-tuning to erode historical readout and action reliance. To tackle this dual-sparsity challenge, we propose \ours{}, a memory framework that enables VLA policies to retain, interpret, and actively act upon past visual evidence. Specifically, \ours{} addresses this challenge through three key designs: (1) \textbf{Multi-Scale Event Memory}, which combines a recent visual window, discrete cosine transform (DCT)-encoded proprioceptive history, and a dynamic keyframe bank to retain critical frames at eviction using visual cues and retrospective motion; (2) \textbf{Representation-Preserving Adaptation}, which constrains Vision-Language Model (VLM) updates via Low-Rank Adaptation (LoRA) while fully adapting the action expert to preserve historical readout without auxiliary visual question answering (VQA) or subtask text supervision; and (3) \textbf{Masked Past-Event Reconstruction}, which trains memory queries to recover frozen DINOv2 features of masked historical events to compensate for sparse action supervision. Among the compared methods, \ours{} achieves state-of-the-art performance, with success rates of \textbf{96.3\%} on RoboTwin-MeM, where it outperforms EventVLA by 21.1 percentage points (pp), as well as \textbf{85.3\%} on RMBench (+17.5 pp) and \textbf{80.9\%} across seven real-world settings on two bimanual platforms (+41.4 pp). Furthermore, counterfactual visual-history interventions yield 92.0\% target-switch accuracy, confirming closed-loop reliance on past visual evidence.

\par\vspace{5pt}
{\small\raggedright
\textbf{Project page:} \projectlink{jiahangbai.github.io/S2Mem/}\par
\textbf{Date:} December 3, 2026\par
\par}
\par\vspace{4pt}
{\raggedleft
\includegraphics[height=19pt]{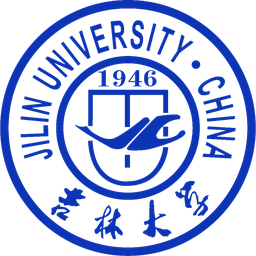}\hspace{6pt}%
\raisebox{4pt}{\includegraphics[height=10pt]{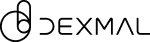}}\hspace{6pt}%
\includegraphics[height=19pt]{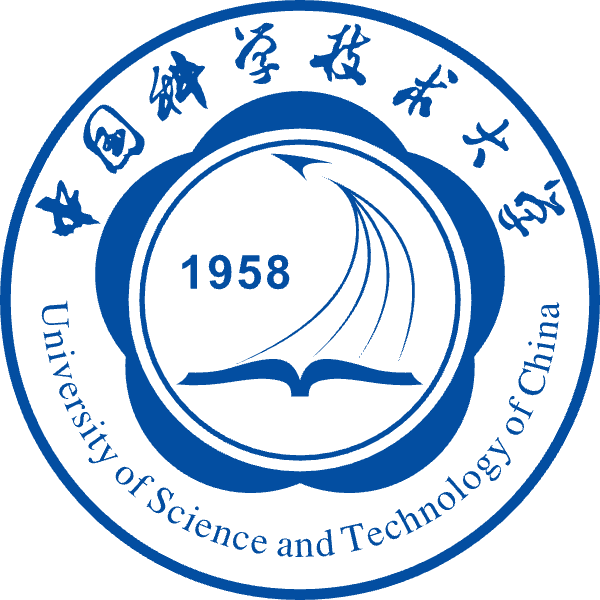}\hspace{6pt}%
\includegraphics[height=19pt]{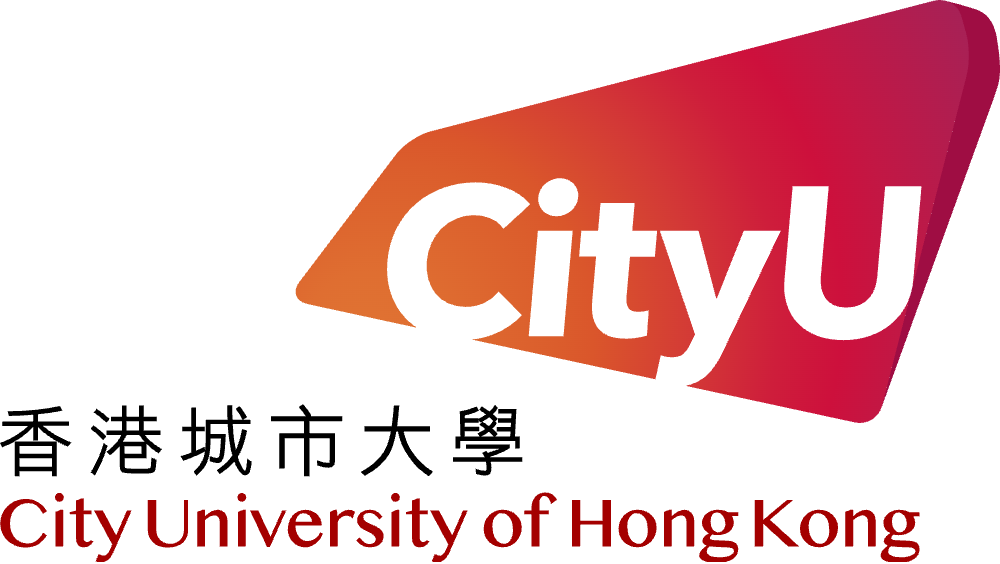}\hspace{6pt}%
\includegraphics[height=19pt]{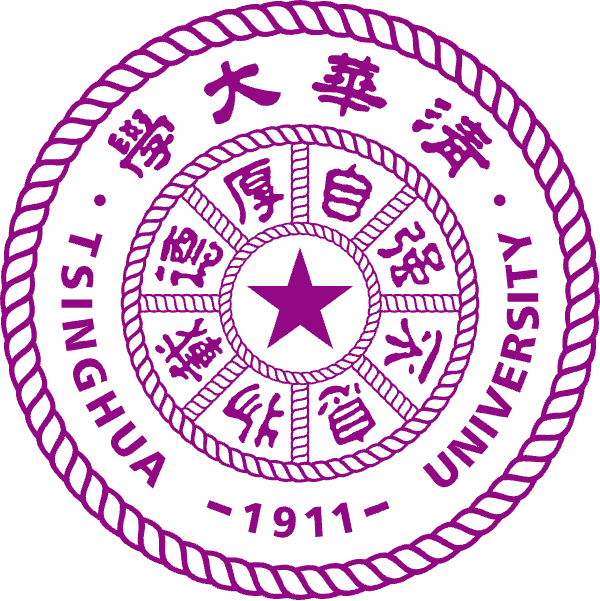}\par}
\end{tcolorbox}
\fi
\section{Introduction}
\label{sec:intro}
In long-horizon manipulation, decisive task cues---such as hidden object identities, interaction orders, or action counts---often vanish before the final decision occurs. For example, when a robot inspects objects beneath three covers and re-closes them, it must later pick the corresponding visible items in their reveal order, even though different reveal sequences leave the workspace in the exact same current view (Fig.~\ref{fig:teaser}(a)). Such decisions are non-Markovian with respect to current inputs. Generalist Vision--Language--Action (VLA) models including RT-2~\cite{zitkovich2023rt2}, OpenVLA~\cite{kim2024openvla}, and $\pi_0$~\cite{black2024pi0} transfer pretrained visual--language knowledge to control, but current-view conditioning cannot resolve this ambiguity.

\begin{figure}[!t]
\centering
\includegraphics[width=\textwidth]{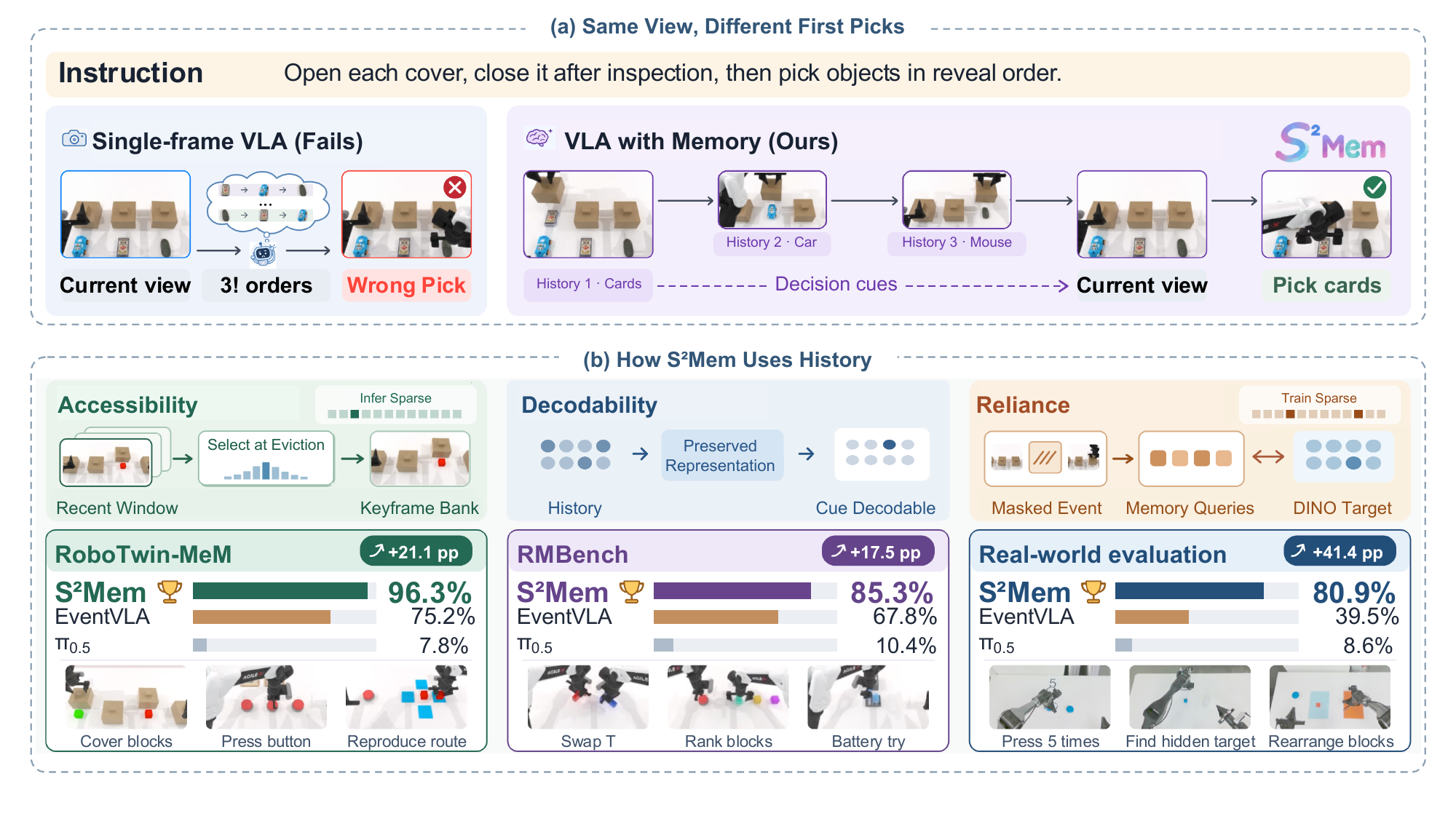}
\caption{\textbf{Same view, different first picks.} (a) Different reveal histories can produce the same current view but require different first picks. (b) Brief evidence and sparse history-dependent training signals motivate Accessibility, Decodability, and Behavioral Reliance, addressed through event memory, constrained backbone adaptation, and masked past-event reconstruction. Scorecards show mean success and gains over EventVLA on RoboTwin-MeM, RMBench, and real-world evaluation, which averages five standard tasks and two OOD settings.}
\label{fig:teaser}
\label{fig:overview}
\end{figure}

Memory-augmented policies extend historical context through recent-frame aggregation~\cite{li2026multiframe}, latent perceptual--cognitive compression in MemoryVLA~\cite{shi2025memoryvla,shi2026memoryvlapp}, and explicit keyframe storage with future-frame prediction in EventVLA~\cite{yang2026eventvla}. Yet these methods primarily address what to store, implicitly assuming that once past cues are compressed into latent tokens or retained as visual keyframes, the policy will naturally decode and act on them. While HALO~\cite{shah2026halo} and Multi-Scale Embodied Memory~\cite{torne2026mem} promote historical reading via auxiliary history QA or subtask text annotations, methods trained purely from demonstrations leave a critical gap: even when decisive keyframes are accurately retained, the policy may still fail to interpret their semantics or alter its actions accordingly.

\emph{Dual sparsity} explains why storage alone is insufficient: decisive cues are fleeting at inference, with their relevance often apparent only after subsequent interaction, whereas most training actions are predictable from the current view alone and provide sparse supervision for historical reasoning. Under such current-view dominance, unrestricted action fine-tuning erodes pretrained visual--language readout while allowing the action head to ignore historical context. Expanding historical inputs therefore does not ensure that a policy learns how to interpret and use them.

Our controlled experiments confirm this bottleneck: even with ground-truth keyframes retained in the bank and queries disabled, full fine-tuning (FT) achieves only 54.0\% success, whereas representation-preserving adaptation reaches 90.0\% (+36.0\,pp). Reading history requires relating previously revealed objects to the instruction---capabilities that sparse action supervision fails to sustain under unrestricted updates. Lower weight drift, higher pretrained-feature alignment, and stronger identity readout confirm the necessity of preserving these capabilities alongside evidence storage.

Effective historical evidence use requires accessibility at decision time, decodability of task-relevant content, and behavioral reliance on that content. \ours{} addresses this challenge through three complementary designs (Fig.~\ref{fig:teaser}(b)):

\noindent\textbf{Multi-Scale Event Memory (MEM).} MEM uses a visual--motion event selector to score frames at eviction from visual cues and retrospective motion context. Discrete cosine transform (DCT)-encoded history also supplies compact motion context for repeated interactions.

\noindent\textbf{Representation-Preserving Adaptation (RPA).} Rather than relying on auxiliary history QA~\cite{zhang2026mem4act} or subtask text supervision~\cite{torne2026mem}, RPA preserves historical interpretation through asymmetric adaptation: low-rank adaptation (LoRA) constrains Vision--Language Model (VLM) updates while the action expert adapts at full capacity.

\noindent\textbf{Masked Past-Event Reconstruction (MPE).} MPE supervises queries to recover frozen DINOv2 features of masked historical events, providing direct content supervision alongside sparse action labels; closed-loop interventions test the resulting behavioral reliance.

Our contributions are summarized as follows:
\begin{itemize}
\setlength{\itemsep}{2pt}
\setlength{\parskip}{0pt}
\item We identify dual sparsity and the historical-readout bottleneck, organizing evidence use around accessibility, decodability, and behavioral reliance.
\item We introduce \ours{}, combining visual--motion selection at eviction, asymmetric representation-preserving adaptation, and masked past-event reconstruction without auxiliary visual question answering (VQA) or subtask text annotations.
\item \ours{} achieves 96.3\% on RoboTwin-MeM, 85.3\% on RMBench, and 80.9\% across seven real-world settings. Controlled diagnostics and visual-history interventions connect these gains to evidence retention, historical readout, and closed-loop use.
\end{itemize}

\section{Related Work}
\label{sec:related}
\noindent\textbf{Memory Storage and Selection.}
Multi-frame aggregation~\cite{li2026multiframe} and native-video methods such as SimpleMemVLA~\cite{yin2026simplememvla} retain sampled history for selection at read time. Storage-time compression includes perceptual--cognitive banks~\cite{shi2025memoryvla,shi2026memoryvlapp}, hierarchical visual--linguistic memory~\cite{torne2026mem}, recurrent or evolving states~\cite{li2026rememvla,na2026evomemvla,yu2026divideandremember}, and diverse event memory~\cite{wang2026dimwam}. EventVLA predicts upcoming keyframes to guide storage~\cite{yang2026eventvla}. Our eviction-time selection uses motion observed after frame arrival to inform retention.

\noindent\textbf{Representation Preservation for Historical Readout.}
Preserving pretrained capabilities during control adaptation motivates frozen visual representations~\cite{nair2022r3m,majumdar2023vc1}, gradient insulation between the action expert and VLM~\cite{driess2025ki}, frozen prior experts~\cite{guo2026priorvla}, and lightweight policy bridges~\cite{wang2025vlaadapter}. LoRA restricts adaptation capacity~\cite{hu2021lora,kim2025openvlaoft} and can reduce forgetting relative to full fine-tuning~\cite{biderman2024lora}. Whereas Mem4Act~\cite{zhang2026mem4act} and Multi-Scale Embodied Memory~\cite{torne2026mem} use history QA and subtask text, respectively, our constrained VLM adaptation preserves historical readout without either form of supervision.

\noindent\textbf{Supervision for Historical Evidence Use.}
LoopWAM~\cite{guo2026loopwam} and $\pi^*_{0.6}$ with RECAP~\cite{physicalintelligence2025pistar06} learn across episodes from deployment experience. Within an episode, Past-Token Prediction reconstructs earlier actions~\cite{villasevil2025ptp}, ReMem-VLA predicts past observations~\cite{li2026rememvla}, and HAMLET uses temporal contrast~\cite{koo2026hamlet}. Building on masked representation learning~\cite{he2022mae,assran2023ijepa}, MPE targets timestamp-localized interaction events: it masks their visual evidence from memory queries and supervises recovery of frozen spatial features. This directly supervises historical content alongside action imitation.

\noindent\textbf{Memory-Dependent Manipulation Benchmarks.}
RMBench~\cite{chen2026rmbench} distinguishes tasks requiring one past observation, $M(1)$, from those requiring multiple observations, $M(n)$, to resolve current-state ambiguity. RoboTwin-MeM~\cite{yang2026eventvla} targets transient evidence revealed during interaction. We complement task-level evaluation with retention measurements, representation diagnostics, and history interventions that examine the availability, decodability, and behavioral influence of this evidence.

\ifdefined\iflatexml\else\begin{figure}[!t]
\centering
\includegraphics[width=.94\textwidth]{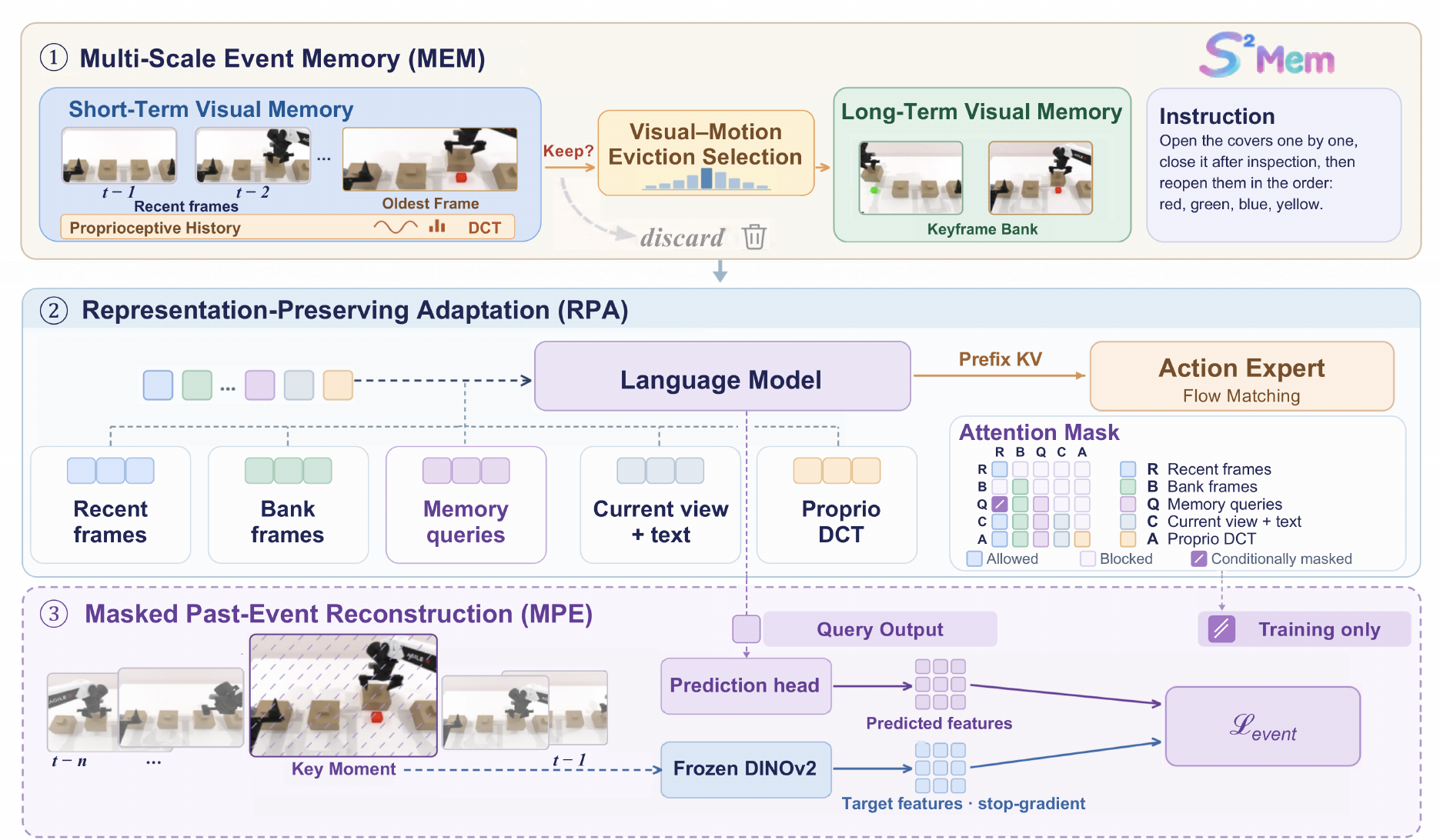}
\caption{\textbf{Architecture of \ours{} and its attention structure.}
\emph{Retain:} the visual--motion event selector scores the oldest recent frame at eviction using visual and motion cues and writes selected frames to a dynamic keyframe bank. \emph{Adapt:} the VLM, adapted with LoRA, reads recent frames, bank frames, memory queries, the current view with instruction, and DCT proprioceptive tokens, and the action expert reads the full prefix KV. \emph{Supervise (training only):} query outputs predict frozen DINOv2 features of a masked past event. Right: each row reads the columns in which it is shaded.}
\label{fig:arch}
\end{figure}
\fi

\setcounter{dbltopnumber}{2}
\renewcommand{\dbltopfraction}{0.95}
\renewcommand{\textfraction}{0.05}

\section{Method}
\label{sec:method}
\ifdefined\iflatexml\begin{figure}[!t]
\centering
\includegraphics[width=.94\textwidth]{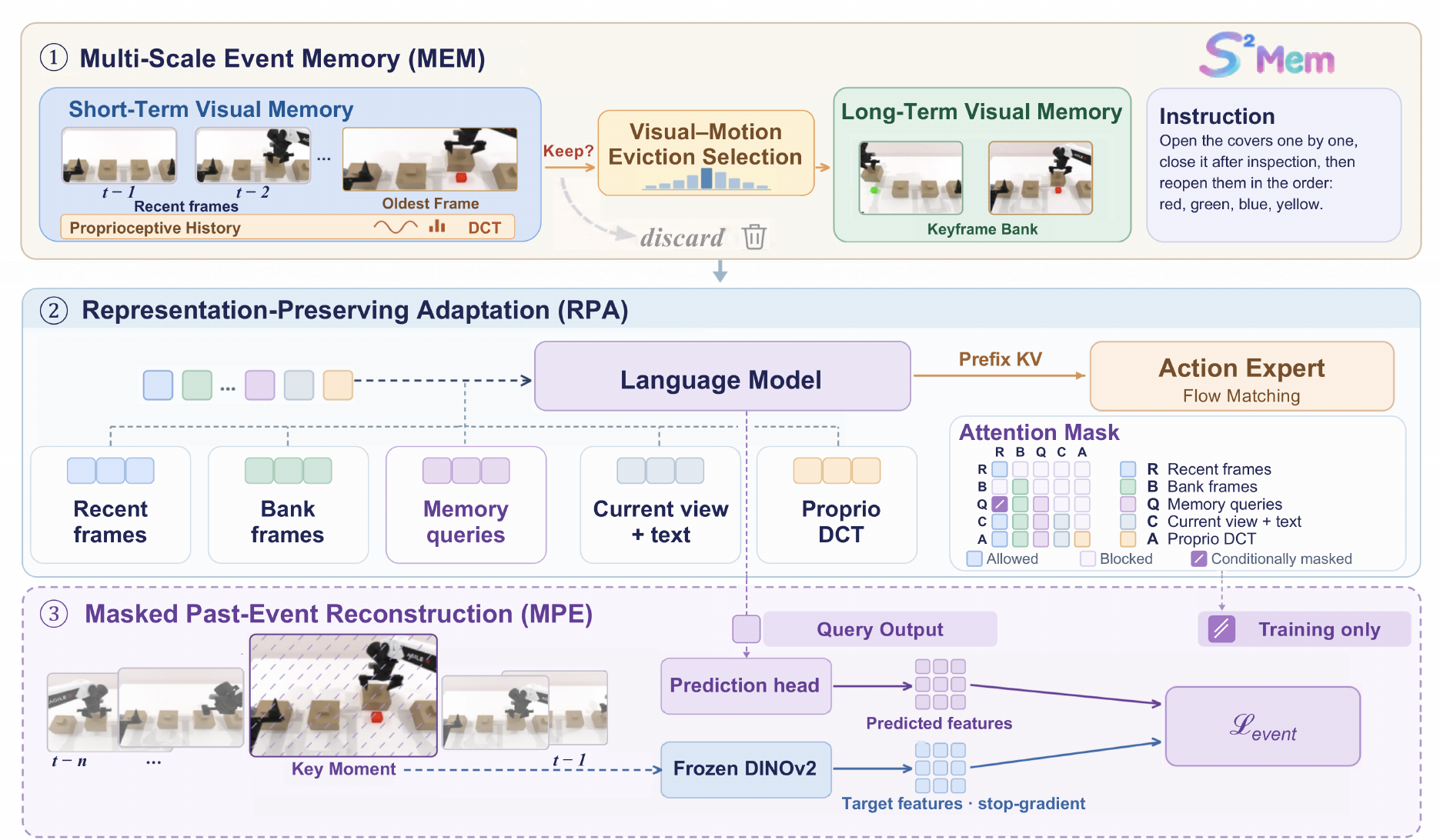}
\caption{\textbf{Architecture of \ours{} and its attention structure.}
\emph{Retain:} the visual--motion event selector scores the oldest recent frame at eviction using visual and motion cues and writes selected frames to a dynamic keyframe bank. \emph{Adapt:} the VLM, adapted with LoRA, reads recent frames, bank frames, memory queries, the current view with instruction, and DCT proprioceptive tokens, and the action expert reads the full prefix KV. \emph{Supervise (training only):} query outputs predict frozen DINOv2 features of a masked past event. Right: each row reads the columns in which it is shaded.}
\label{fig:arch}
\end{figure}
\fi

\subsection{Problem Formulation}
\label{sec:theory}
In Fig.~\ref{fig:teaser}, identical views after the covers close require different first picks depending on the reveal history. Let $O_t$ denote the current visual observation and proprioception, $L$ the instruction, $H_t$ the interaction history, and $Y_t$ the decision target. Given inputs $o_t,\ell,h_t$, the VLA policy generates an action chunk $\hat{\mathbf a}_t\sim\pi_\theta(\cdot\mid o_t,\ell,h_t)$. History provides extra information about the target when
\begin{equation}
I(Y_t;H_t\mid O_t,L)>0.
\end{equation}
To describe how historical information informs action selection, let $m$ denote accessed evidence and $y$ a candidate decision target inferred from it. Marginalizing over both gives the history-conditioned policy:
\begin{equation}
\label{eq:history-chain}
\begin{aligned}
\pi_\theta(\mathbf a_t\mid o_t,\ell,h_t)
&=\sum_{m,y}p_\theta(m\mid o_t,\ell,h_t)\\
&\quad\cdot p_\theta(y\mid m,o_t,\ell,h_t)\\
&\quad\cdot\pi_\theta(\mathbf a_t\mid y,m,o_t,\ell,h_t).
\end{aligned}
\end{equation}
Under dual sparsity, these three factors face distinct failure modes: discarding transient frames deprives $p_\theta(m\mid\cdot)$ of critical evidence; unrestricted fine-tuning can alter pretrained representations, weakening semantic readout in $p_\theta(y\mid m,\cdot)$; and training dominated by actions predictable from current observations can allow $\pi_\theta(\mathbf a_t\mid y,m,\cdot)$ to ignore historical conditions.

Initialized from DM0.5~\cite{dexmal2026opendm}, \ours{} encodes history and current inputs with a VLM whose full prefix KV cache conditions the flow-matching action expert~\cite{lipman2022flowmatching}. MEM preserves evidence at eviction (Sec.~\ref{sec:retention}), RPA maintains historical decodability through constrained adaptation (Sec.~\ref{sec:preservation}), and MPE supplements sparse action supervision with direct event-content learning (Sec.~\ref{sec:mpe}).

\subsection{Multi-Scale Event Memory}
\label{sec:retention}

\begin{wrapfigure}[17]{l}{.48\linewidth}
\centering
\includegraphics[width=\linewidth]{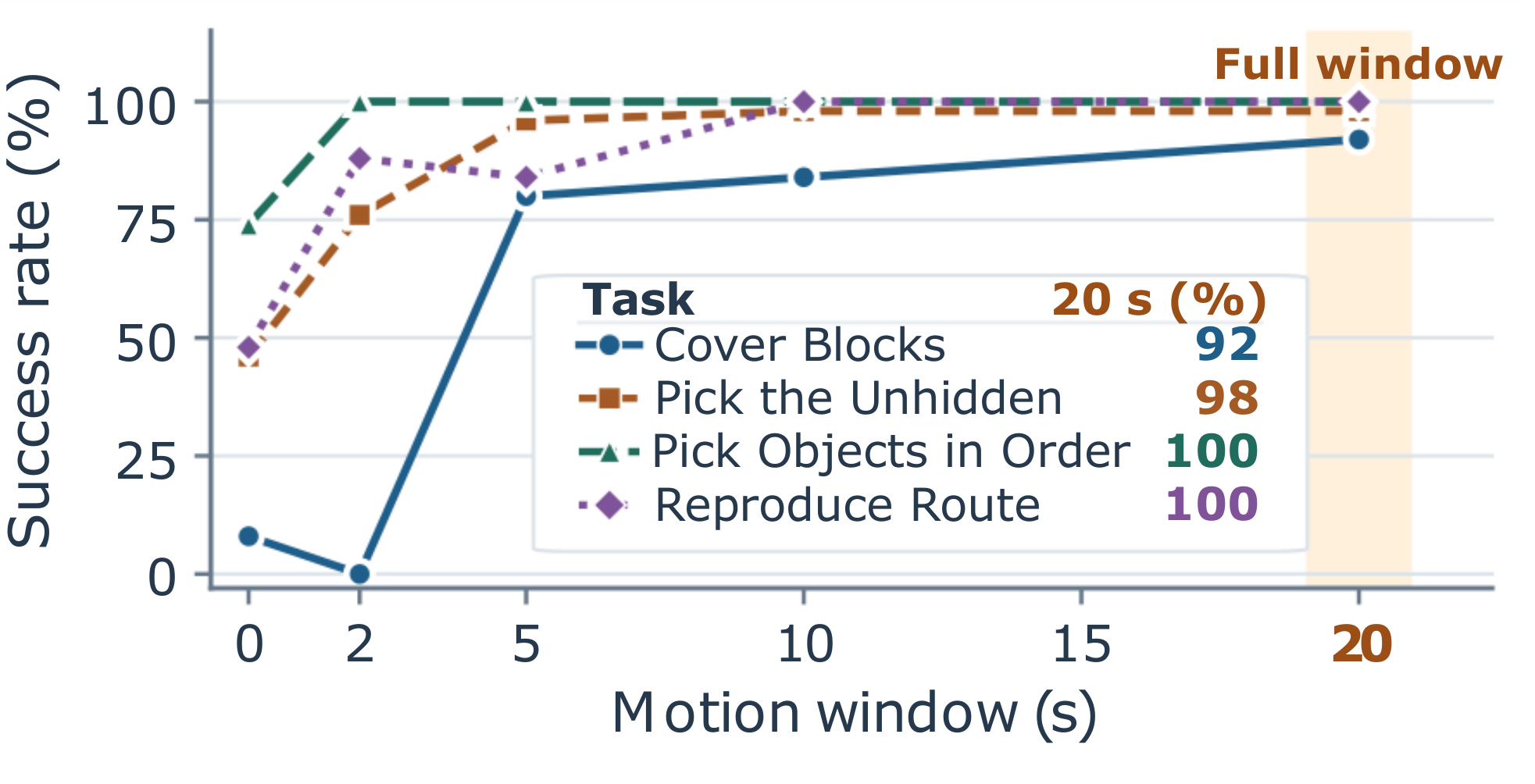}
\caption{\textbf{Closed-loop motion-window sweep.} Four tasks with 50 paired seeds each. At 0\,s, selection occurs at frame arrival. Longer windows provide more post-frame motion context. Cover Blocks peaks at 20\,s after a dip at 2\,s.}
\label{fig:writer}
\end{wrapfigure}
To maintain accessibility, MEM combines a recent visual window $\mathcal W_t$ with a dynamic keyframe bank $\mathcal M_t$. Frames enter at a fixed rate; before eviction, a visual--motion event selector scores the oldest frame using visual cues and motion observed since its arrival and writes selected frames to the bank. The bank retains up to 16 frames, replacing its oldest entry at capacity. Frames remain directly readable in $\mathcal W_t$ before eviction, so actions need not wait for bank insertion; selection uses the visual evidence and accumulated motion context to decide long-term retention without accessing observations beyond the current step.

At eviction, the selector concatenates a projected frozen visual feature of the candidate frame with pooled local DCT and global motion features. Let $\boldsymbol\phi_t$ denote this fused vector and $\boldsymbol p_t=\operatorname{softmax}(f_{\mathrm{sel}}(\boldsymbol\phi_t))$ the distribution over 31 offsets ($-15$ to $+15$ steps) and one no-event class. Sparse interaction timestamps from trajectory logs define the target class $y_t$ and the past-event reconstruction targets. The selector is trained separately with categorical cross-entropy,
\begin{equation}
\Lwrite=-\frac{1}{|\mathcal{T}|}\sum_{t\in\mathcal{T}}\log p_{t,y_t},
\end{equation}
where $\mathcal{T}$ is the set of candidate-frame indices. Where enabled, the policy receives eight proprioceptive tokens derived from local DCT coefficients and sampled global motion, projected to the VLM embedding width. Writing annotated keyframes at eviction speeds training and matches selector-based training closely (96.3\% vs.\ 96.0\% on RoboTwin-MeM). At deployment, the selector scores departing frames using visual features and robot state. Bank tokens are encoded without attending to recent frames.

\subsection{Representation-Preserving Adaptation}
\label{sec:preservation}
Reading retained keyframes requires cross-time semantic understanding and instruction grounding, motivating a stable VLM reader alongside a fully trainable action expert for continuous control. When action targets mostly depend on current observations, unrestricted updates can perturb historical-readout features with little supervision to maintain them.

RPA allocates adaptation capacity asymmetrically: standard rank-16 LoRA~\cite{hu2021lora} updates the language model's attention and MLP projections while its original weights and the vision tower remain frozen. Memory queries, the selector, the proprioceptive encoder, and the action expert remain trainable. This combines constrained semantic adaptation with full action-side capacity, without auxiliary history QA or subtask text supervision. The full fine-tuning (FT) baseline also freezes the vision tower, so the comparison isolates full versus low-rank language-model updates (Sec.~\ref{sec:reliance}).

\subsection{Masked Past-Event Reconstruction}
\label{sec:mpe}
Action imitation specifies what to do without necessarily revealing the supporting historical content. MPE directly supervises this content by masking a timestamp-localized event from queries and training them to recover its visual features. Each valid sample targets the earliest interaction timestamp aligned to a recent frame within half a sampling interval. As the window advances, earlier events can serve as bank context. Only samples with an aligned event contribute to reconstruction, and the mask in \cref{fig:arch} hides the selected recent slot and its trailing separator from queries, leaving the remaining recent slots and bank accessible. The current view and instruction follow the queries in the input sequence, and bank tokens cannot access recent slots. To reconstruct event representations rather than raw pixels, a frozen DINOv2 encoder~\cite{oquab2023dinov2} separately encodes the masked frame, providing pooled patch features as a fixed, spatially structured target for the projected queries.

For training samples with a valid target, we project the contextualized queries $R^{(i)}$ with $g$ and minimize their mean patchwise cosine distance to the frozen features $Y^{(i)}$.
\begin{equation}
\Levent=\frac{1}{|V|}\sum_{i\in V}\overline{1-\cos\bigl(g(R^{(i)}),Y^{(i)}\bigr)}.
\end{equation}
Here $V$ is the set of samples with valid targets and the bar averages over patches. The loss supervises one event representation at a time, while the action expert reads the full prefix to predict actions.

\label{sec:training}

\noindent\textbf{Training Objective.} With the selector trained separately, policy training combines flow matching and masked past-event reconstruction:
\begin{equation}
\mathcal{L}=\Lfm+\lambda_{\rm e}\Levent.
\end{equation}
At deployment, the selector writes the bank and the VLM still produces the memory query states. The teacher and reconstruction loss are used only during training. See the supplement for implementation details, including visual feature extraction and fusion.

\section{Experiments}
\label{sec:exp}

\begin{table}[!t]
\centering
\caption{\textbf{Success rate (\%) on RoboTwin-MeM.} The first two groups report results from EventVLA~\cite{yang2026eventvla}. In the shared setup, we train and evaluate EventVLA (VA+KEM) and our policies in the same environment. Bold and underlining mark the best and second-best distinct values, including ties.}
\label{tab:main}
\footnotesize
\setlength{\tabcolsep}{2.3pt}
\renewcommand{\arraystretch}{1.0}
\begin{tabular}{lccccccccc}
\toprule
\ifdefined\iflatexml
\multirow[c]{2}{*}{Method} & Rearrange & Put~Back & Pick~Objects & Pick~the & Cover~Blocks & Find~Seal~and & Reproduce & Press~Button & \multirow[c]{2}{*}{Avg.} \\
 & Blocks~Hard & Block~Hard & in~Order & Unhidden~Block & Hard & Seal~Stamp & Route & Keyframe &  \\
\else
Method & \robotwintask{Rearrange}{Blocks Hard} & \robotwintask{Put Back}{Block Hard} & \robotwintask{Pick Objects}{in Order} & \robotwintask{Pick the}{Unhidden Block} & \robotwintask{Cover Blocks}{Hard} & \robotwintask{Find Seal and}{Seal Stamp} & \robotwintask{Reproduce}{Route} & \robotwintask{Press Button}{Keyframe} & Avg. \\
\fi
\midrule
\multicolumn{10}{@{}l}{\textit{Agent-based methods}} \\
Mem-0~\cite{chen2026rmbench} & 0.0 & 0.0 & 0.0 & 0.0 & 0.0 & 0.0 & 0.0 & 0.0 & 0.0 \\
MemER~\cite{sridhar2025memer} & 32.0 & 4.0 & 12.0 & 2.0 & 0.0 & 26.0 & 3.0 & 5.0 & 10.5 \\
\midrule
\multicolumn{10}{@{}l}{\textit{VLA policies}} \\
QwenOFT~\cite{yang2026eventvla} & 3.0 & 26.0 & 0.0 & 0.0 & 0.0 & 0.0 & 0.0 & 1.0 & 3.8 \\
MemoryVLA (OpenVLA)~\cite{shi2025memoryvla} & 12.0 & 0.0 & 0.0 & 1.0 & 0.0 & 10.0 & 2.0 & 14.0 & 4.9 \\
$\pi_{0.5}$~\cite{black2025pi05} & 20.0 & 19.0 & 1.0 & 14.0 & 0.0 & 8.0 & 0.0 & 0.0 & 7.8 \\
MemoryVLA (QwenOFT)~\mbox{\cite{shi2025memoryvla}} & 39.0 & 0.0 & 1.0 & 9.0 & 1.0 & 11.0 & 0.0 & 25.0 & 10.8 \\
EventVLA (VA+KEM)~\cite{yang2026eventvla} & 62.0 & 93.0 & \underline{90.0} & \underline{54.0} & \underline{94.0} & 63.0 & \underline{98.0} & 48.0 & \underline{75.2} \\
\midrule
\multicolumn{10}{@{}l}{\textit{Shared setup}} \\
EventVLA (reproduced)~\cite{yang2026eventvla} & 64.0 & \underline{96.0} & 54.0 & 46.0 & \bestnumber{98.0} & \underline{68.0} & 82.0 & \underline{62.0} & 71.3 \\
\ours{} (Recent Only) & \underline{90.0} & 28.0 & 16.0 & 26.0 & 2.0 & 62.0 & 2.0 & 18.0 & 30.5 \\
\rowcolor{resultblue}\textbf{\ours} & \bestnumber{100.0} & \bestnumber{100.0} & \bestnumber{100.0} & \bestnumber{100.0} & 90.0 & \bestnumber{80.0} & \bestnumber{100.0} & \bestnumber{100.0} & \bestnumber{96.3} \\
\bottomrule
\end{tabular}
\end{table}
\begin{table}[!t]
\centering
\caption{\textbf{RMBench success rates (\%).} Overall averages the nine tasks. EventVLA~\cite{yang2026eventvla} reports 66.7\% overall for VA+KEM and provides no per-task or group scores for this variant. Bold and underlining mark the best and second-best distinct values among the listed methods, including ties.}
\label{tab:rmbench}
\footnotesize
\setlength{\tabcolsep}{2.0pt}
\renewcommand{\arraystretch}{1.0}
\begin{tabular}{lcccccccccccc}
\toprule
& \multicolumn{6}{c}{$M(1)$} & \multicolumn{5}{c}{$M(n)$} & \\
\cmidrule(lr){2-7}\cmidrule(lr){8-12}
Method & \taskhead{Observe\\\& Pick Up} & \taskhead{Rearrange\\Blocks} & \taskhead{Put Back\\Block} & \taskhead{Swap\\Blocks} & \taskhead{Swap\\T} & Avg. & \taskhead{Battery\\Try} & \taskhead{Blocks\\Ranking Try} & \taskhead{Cover\\Blocks} & \taskhead{Press\\Button} & Avg. & \taskhead{Overall\\Avg.} \\
\midrule
\multicolumn{13}{@{}l}{\textit{Agent-based methods}} \\
MemER~\cite{sridhar2025memer} & 7.0 & 17.0 & 0.0 & 14.0 & 7.0 & 9.0 & 27.0 & 0.0 & 6.0 & 0.0 & 8.3 & 8.7 \\
HarnessVLA (Codex)~\cite{zhang2026harnessvla,wen2026orchestra} & 10.0 & 32.0 & 62.0 & 18.0 & 5.0 & 25.4 & 24.0 & 20.0 & 26.0 & 44.0 & 28.5 & 26.8 \\
Mem-0~\cite{chen2026rmbench} & 4.0 & 89.0 & 90.0 & 67.0 & 14.0 & 52.8 & 28.0 & 18.0 & 68.0 & 0.0 & 28.5 & 42.0 \\
\midrule
\multicolumn{13}{@{}l}{\textit{World-action models}} \\
LiLa-WAM~\cite{yang2026lila,jiang2026arwam} & 10.0 & 20.0 & 14.0 & 10.0 & 18.0 & 14.4 & 24.0 & 30.0 & 0.0 & 0.0 & 13.5 & 14.0 \\
LingBot-VA~\cite{li2026lingbotva,yang2026memorywam} & 13.0 & \bestnumber{100.0} & \bestnumber{100.0} & \underline{99.0} & \bestnumber{88.0} & \bestnumber{80.0} & 41.0 & \bestnumber{100.0} & 79.0 & \underline{84.0} & \underline{76.0} & \underline{78.2} \\
\midrule
\multicolumn{13}{@{}l}{\textit{VLA policies}} \\
QwenOFT~\cite{yang2026eventvla} & 0.0 & 0.0 & 0.0 & 0.0 & 0.0 & 0.0 & 14.0 & 37.0 & 0.0 & 0.0 & 12.8 & 5.6 \\
$\pi_{0.5}$~\cite{black2025pi05} & 9.0 & 13.0 & 11.0 & 24.0 & 15.0 & 14.4 & 16.0 & 6.0 & 0.0 & 0.0 & 5.5 & 10.4 \\
MemoryVLA (QwenOFT)~\mbox{\cite{shi2025memoryvla}} & 2.0 & 53.0 & 81.0 & 76.0 & 9.0 & 44.2 & 33.0 & 53.0 & 69.0 & 0.0 & 38.8 & 41.7 \\
Mem4Act~\cite{zhang2026mem4act} & \bestnumber{22.0} & \underline{99.0} & \bestnumber{100.0} & \bestnumber{100.0} & 63.0 & 76.8 & 29.0 & 26.0 & \bestnumber{100.0} & 10.0 & 41.3 & 61.0 \\
EventVLA (VA only)~\cite{yang2026eventvla} & \underline{21.0} & 96.0 & \underline{95.0} & 96.0 & \underline{87.0} & \underline{79.0} & 35.0 & 81.0 & \underline{97.0} & 3.0 & 54.0 & 67.8 \\
\midrule
\multicolumn{13}{@{}l}{\textit{Ours}} \\
\ours{} (Recent Only) & 5.0 & 24.0 & 27.0 & 92.0 & 29.0 & 35.4 & \underline{58.0} & \bestnumber{100.0} & 17.0 & 3.0 & 44.5 & 39.4 \\
\rowcolor{resultblue}\textbf{\ours} & 16.0 & \bestnumber{100.0} & \bestnumber{100.0} & \bestnumber{100.0} & 84.0 & \bestnumber{80.0} & \bestnumber{80.0} & \underline{98.0} & \bestnumber{100.0} & \bestnumber{90.0} & \bestnumber{92.0} & \bestnumber{85.3} \\
\bottomrule
\end{tabular}
\end{table}
\subsection{Experimental Setup}
\label{sec:setup}

\noindent\textbf{Benchmarks.}
RoboTwin-MeM~\cite{yang2026eventvla} uses eight bimanual tasks in RoboTwin~2.0~\cite{chen2025robotwin} to test recall of transient cues, such as a color briefly revealed under a cover. RMBench~\cite{chen2026rmbench} groups nine tasks by memory demand. Five $M(1)$ tasks require one past observation and four $M(n)$ tasks require multiple observations or events. The $M(1)$ tasks also assess general manipulation skills. Our real-world tasks on Mobile ALOHA~\cite{fu2024mobilealoha} and DOS W1~\cite{dexmal2026dosw1} test ordered recall, counting, hidden-target search, and rearrangement.

\noindent\textbf{Baselines and Controlled Comparisons.}
We assess overall performance against published baselines and examine memory mechanisms through controlled comparisons; on RoboTwin-MeM, we also retrain and evaluate EventVLA (VA+KEM)~\cite{yang2026eventvla} using the same RoboTwin-MeM environment, 50 training demonstrations per task, and 50 evaluation seeds per task as our policies. To isolate memory and adaptation effects from backbone differences, Sec.~\ref{sec:analysis} (\cref{tab:abl}) compares configurations under the same DM0.5 backbone, dataset, training budget, and evaluation protocol.

\noindent\textbf{Evaluation Protocol.}
We run 50 evaluation episodes per task on both RoboTwin-MeM and RMBench, totaling 400 and 450 episodes per policy, respectively. Each standard real-world task uses 20 Mobile ALOHA and 10 DOS W1 trials per method. The two hard tasks and both OOD settings each use 30 Mobile ALOHA trials per method. We report success rates and unweighted task means (see supplement).

\subsection{Main Benchmark Results}
\label{sec:main}
\noindent\textbf{RoboTwin-MeM.}
\ours{} achieves 96.3\% across eight tasks (385/400; pooled Wilson 95\% CI: 93.9--97.7\%; \cref{tab:main}), 65.8\pp above DM0.5 with recent history alone, and 21.1\pp and 25.0\pp above the published and reproduced EventVLA (VA+KEM) results, respectively. The largest gains over our reproduction are on Pick the Unhidden Block (+54.0\pp) and Pick Objects in Order (+46.0\pp), where the current view leaves the target or reveal order unresolved, highlighting gains on decisions that depend on previously revealed evidence.

\noindent\textbf{RMBench.}
\ours{} achieves 85.3\% overall (384/450, \cref{tab:rmbench}), 45.9\pp above the DM0.5 Recent Only baseline and 17.5\pp above EventVLA (VA only). It matches LingBot-VA at 80.0\% on $M(1)$ and reaches 92.0\% on $M(n)$, a lead of 16.0\pp. Compared with Recent Only, the full system improves Cover Blocks from 17.0\% to 100.0\% and Press Button from 3.0\% to 90.0\%. On $M(1)$, it reaches 100.0\% on Rearrange Blocks, Put Back Block, and Swap Blocks.

\begin{table}[!t]
\centering
\caption{\textbf{Real-world success rates (\%).} The mean weights all seven settings equally.}
\label{tab:real}
\footnotesize
\setlength{\tabcolsep}{1.5pt}
\renewcommand{\arraystretch}{1.07}
\begin{tabular}{lcccccccc}
\toprule
Method & \shortstack{Press Button\\X Times} & \shortstack{Reveal Blocks\\by Color} & \shortstack{Find hidden\\target} & \shortstack{Press Button\\Hard} & \shortstack{Rearrange\\Blocks} & \shortstack{Press Button\\X Times (OOD)} & \shortstack{Reveal Blocks\\by Color (OOD)} & Average \\
\midrule
$\pi_{0.5}$ & 0.0 & 13.3 & 13.3 & 0.0 & 13.3 & 0.0 & 20.0 & 8.6 \\
EventVLA & 33.3 & 50.0 & 50.0 & 33.3 & 50.0 & 30.0 & 30.0 & 39.5 \\
\rowcolor{resultblue}\textbf{\ours} & \bestnumber{93.3} & \bestnumber{66.7} & \bestnumber{63.3} & \bestnumber{93.3} & \bestnumber{90.0} & \bestnumber{100.0} & \bestnumber{60.0} & \bestnumber{80.9} \\
\bottomrule
\end{tabular}
\end{table}
\begin{figure}[!t]
\centering
\includegraphics[width=\textwidth]{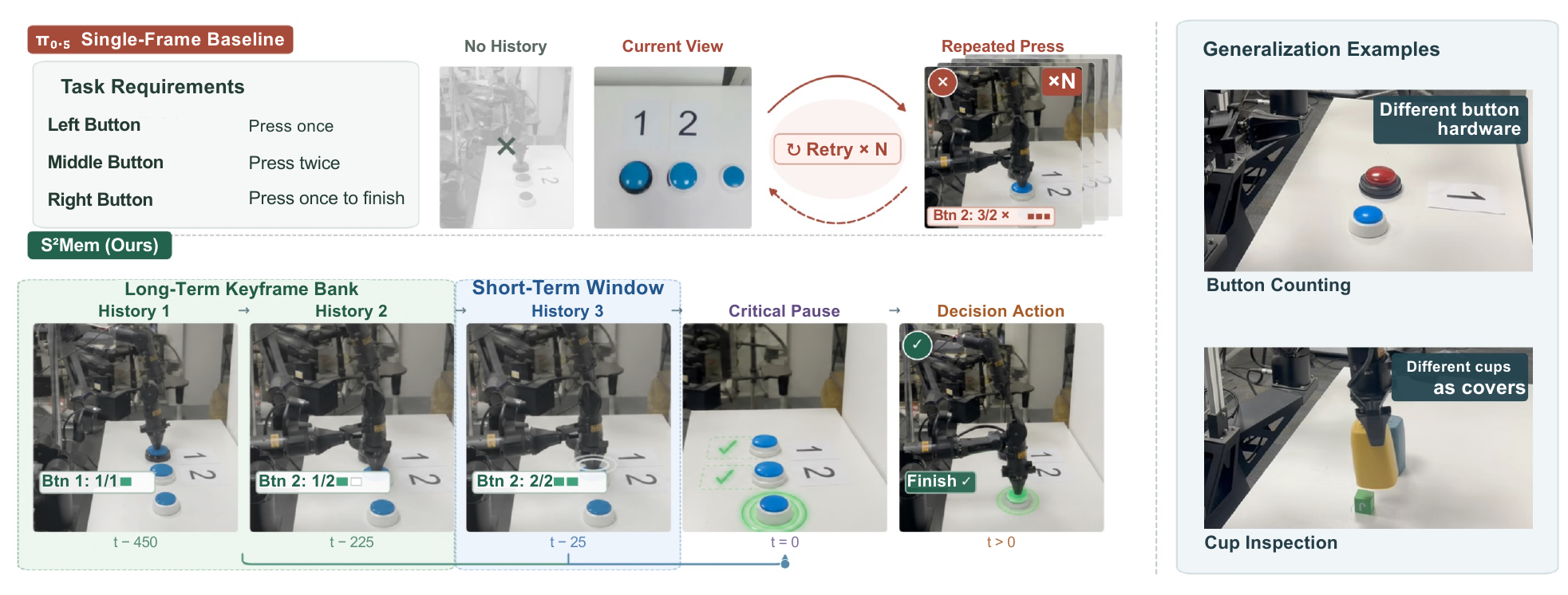}
\caption{\textbf{Why button counting requires history.} Keyframes and recent frames illustrate the evidence available when choosing Finish. The single-frame retry loop uses demonstration imagery, with illustrative time offsets, memory assignments, and press counts. Right panels show changes in button hardware and cover cups.}
\label{fig:real-retry}
\end{figure}
\subsection{Real-World Manipulation}
\label{sec:real}

Across five standard tasks on Mobile ALOHA and DOS W1 and two Mobile ALOHA OOD settings with changed buttons or cups, \ours{} achieves a mean success rate of 80.9\% (\cref{tab:real}), exceeding EventVLA and $\pi_{0.5}$ by 41.4 and 72.3 pp, respectively. It reaches 93.3\% on both standard button tasks. As illustrated in \cref{fig:real-retry}, the current view does not reveal how many presses have already occurred, so the policy must track past presses to decide when to finish. With different button hardware, \ours{} achieves 100.0\% on the counting task, 70.0\pp above EventVLA. With different cups as covers, it reaches 60.0\% on Reveal Blocks by Color, 30.0\pp above EventVLA. These results extend historical evidence use to changed hardware and occluders.

\noindent\textbf{Runtime Efficiency.}
On a single RTX~4090, optimized inference has a median latency of 424--428\,ms per 50-action chunk with ten flow steps, measured from policy input processing through action decoding on fixed snapshots with a warm cache.

\subsection{Ablation Experiments}
\label{sec:analysis}
Twelve controlled configurations (\cref{tab:abl}) quantify how storage, adaptation, and event supervision complement one another, followed by selection, representation, and behavioral diagnostics.
\begin{table}[!t]
\begin{minipage}{\textwidth}
\centering
\captionof{table}{\textbf{Controlled comparisons} (mean success, \%). RPA gain is the difference between RPA and w/o RPA for the same memory configuration, in percentage points. The last row compares Full w/o RPA with Full.}
\label{tab:abl}
\footnotesize
\setlength{\tabcolsep}{5pt}
\begin{tabularx}{.89\textwidth}{Xccccc}
\toprule
Memory configuration & Bank & Query target & w/o RPA & RPA & \mbox{RPA gain (pp)} \\
\midrule
Recent history only & \no & none & 30.5 & 58.0 & $+$27.5 \\
\quad $+$ queries, no bank & \no & \mpe & 63.5 & 79.8 & $+$16.3 \\
\quad $+$ bank, no queries & \ok & none & 54.0 & 90.0 & \bestnumber{+36.0} \\
\quad $+$ bank, future-keyframe queries & \ok & \nfk & 56.5 & 89.5 & $+$33.0 \\
\ours w/o DCT proprioceptive history & \ok & \mpe & 67.5 & 92.0 & $+$24.5 \\
\rowcolor{resultblue}Full (bank $+$ \mpe queries) & \ok & \mpe & \textbf{76.3} & \textbf{96.3} & \bestnumber{+20.0} \\
\bottomrule
\end{tabularx}
\end{minipage}
\end{table}
\noindent\textbf{Twelve Controlled Variants.}
Table~\ref{tab:abl} crosses six memory configurations with two adaptation regimes. Holding adaptation fixed, full memory improves over recent history by 45.8\pp under FT and 38.3\pp under LoRA. MPE queries alone add 33.0/21.8\pp (FT/LoRA), and the bank contributes another 12.8/16.5\pp; conversely, MPE adds 22.3/6.3\pp over the bank alone. Queries strengthen encoding while the bank retains earlier evidence, yielding complementary gains.

\noindent\textbf{Why Reconstruct Past Events?}
With the bank fixed, replacing future-keyframe prediction with MPE improves success by 19.8/6.8\pp (FT/LoRA; \cref{fig:reliance}b). Both supervise queries, but MPE targets past evidence needed for the current decision, such as a previously revealed object, rather than subsequent observations. Under RPA, future prediction reaches 89.5\%, close to 90.0\% without queries, while MPE reaches 96.3\%. Past-event supervision thus better supports retrospective decisions.

\noindent\textbf{Motion History and Adaptation.}
Removing DCT costs 8.8/4.3\pp. RPA improves all six configurations by 16.3--36.0\pp, with its largest gain when the bank is enabled but queries are absent: 54.0\% to 90.0\%. Why does adaptation matter when evidence is already retained?

\begin{figure}[!t]
\centering
\includegraphics[width=.9\linewidth,height=117pt,keepaspectratio]{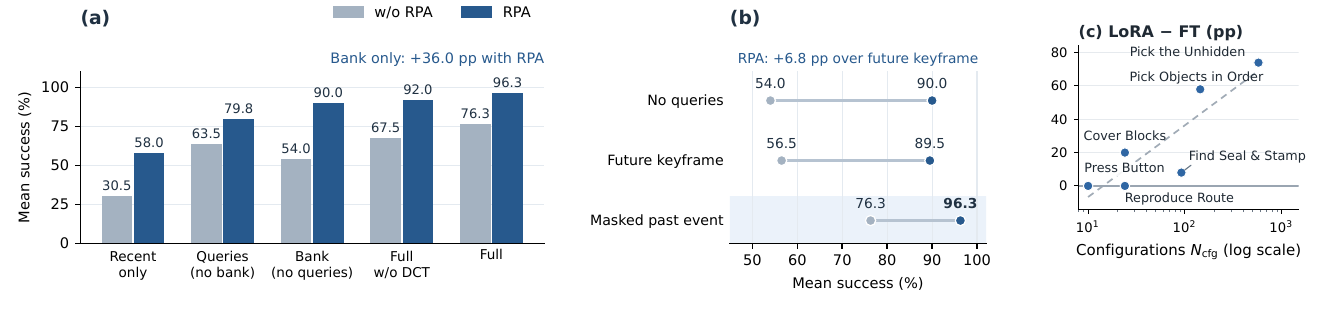}
\caption{\textbf{Component ablations.} (a) Mean success across memory configurations with and without RPA. (b) Query supervision variants with the keyframe bank enabled. (c) Full-model LoRA gains over FT versus discrete task configuration counts, with a fit on the log-scaled axis.}
\label{fig:reliance}
\end{figure}
\subsection{Accessibility: Selection Timing and Retention}
\label{sec:retention-exp}
To test whether transient evidence remains accessible beyond the recent window, we compare selection strategies under the same 16-slot budget. On Cover Blocks, visual--motion selection at eviction reaches 90.0\%, exceeding arrival-time selection at 76.0\% and matching the causal oracle. In a separate selector replacement test, the learned selector completes 46/50 trials, compared with 0/50 for each of four replacement rules.

Post-frame motion helps distinguish inspection from transit. At 20\,s, success reaches 92.0\% on Cover Blocks and 98.0\% on Unhidden, up from 8.0\% and 46.0\% at arrival. Pick Objects in Order and Reproduce Route reach 100.0\% (\cref{fig:writer}). On fixed trajectory replays, the 20\,s window raises new-event recall by 28.5\pp on Cover Blocks. Predicting temporal offsets raises recall from 31.1\% to 94.1\% at 98.5\% precision.

Shifting training timestamps by one to two frames changes event-localization F1 from 96.3\% to 94.8\%. Real-robot task success stays at 80.0\% under timestamp shifts and declines as the fraction of incorrect labels increases. A training-free selector using motion change and spatial novelty reaches 77.6\% (\cref{tab:real-robustness}). The supplement details both protocols.

\begin{table}[!t]
\centering\footnotesize
\caption{\textbf{Real-robot robustness ablations.} Each setting uses 210 trials.}
\label{tab:real-robustness}
\setlength{\tabcolsep}{3pt}
\begin{tabular}{p{.36\columnwidth}p{\dimexpr\columnwidth-.36\columnwidth-8.4em-6pt\relax}rr}
\toprule
Category & Setting & SR (\%) & $\Delta$ (pp) \\
\midrule
Temporal robustness & Timestamp shift & 80.0 & $-0.9$ \\
Label robustness & 5\% incorrect labels & 78.6 & $-2.3$ \\
 & 10\% incorrect labels & 75.2 & $-5.7$ \\
Alternative selector & Training-free rule & 77.6 & $-3.3$ \\
\midrule
\rowcolor{resultblue}\textbf{Reference} & \textbf{Full \ours} & \textbf{80.9} & -- \\
\bottomrule
\end{tabular}
\end{table}

\subsection{Decodability: Representation Preservation}
\label{sec:reliance}
\begin{table}[!t]
\centering
\caption{\textbf{Matched adaptation diagnostics.} FT and LoRA share a frozen vision tower, data split, and training budget. The randomized VLM scores 50.0\% on the layer-averaged identity probe.}
\label{tab:rpa_diagnostics}
\small
\setlength{\tabcolsep}{3pt}
\begin{tabular*}{\columnwidth}{@{\extracolsep{\fill}}lcc@{}}
\toprule
Diagnostic & Full FT & LoRA (Ours) \\
\midrule
Mean weight drift (\%) $\downarrow$ & 28.4 & \textbf{6.8} \\
Final-layer CKA $\uparrow$ & 0.491 & \textbf{0.626} \\
Mean identity probe (\%) $\uparrow$ & 76.0 & \textbf{93.0} \\
\midrule
Training success (\%) & \textbf{99.0} & 94.0 \\
Held-out success (\%) $\uparrow$ & 74.0 & \textbf{90.0} \\
Generalization gap (pp) $\downarrow$ & 25.0 & \textbf{4.0} \\
\bottomrule
\end{tabular*}
\end{table}
With the bank fixed and queries disabled, RPA raises success from 54.0\% to 90.0\% (\cref{tab:abl}), showing that availability alone does not determine memory gains. Table~\ref{tab:rpa_diagnostics} examines this gap through drift, feature alignment, and historical readout.

RPA reduces weight drift from 28.4\% to 6.8\%, increases final-layer CKA from 0.491 to 0.626, and improves layer-averaged identity readout from 76.0\% to 93.0\%. Although FT achieves higher training success (99.0\% vs.\ 94.0\%), RPA generalizes better (90.0\% vs.\ 74.0\% held-out success), narrowing the gap from 25.0 to 4.0\pp. These diagnostics connect preservation, historical readout, and generalization.

With only 50 demonstrations per task, full-model RPA gains reach 74.0/58.0\pp on Pick the Unhidden Block and Pick Objects in Order, which admit 576/144 discrete configurations (\cref{fig:reliance}c). Together, these results support preserving the ability to interpret stored evidence when transferring learned decisions across task combinations, without auxiliary history QA or subtask text supervision.

\begin{table}[!t]
\centering
\caption{\textbf{Closed-loop counterfactual history interventions.} A scores individual rollouts. B scores pairs under a visual-only intervention with current inputs and full robot-state history fixed.}
\label{tab:counterfactual}
\scriptsize
\setlength{\tabcolsep}{3pt}
\begin{tabular*}{\columnwidth}{@{\extracolsep{\fill}}lrr@{}}
\toprule
\multicolumn{3}{@{}l}{\textit{A. Full-history swap (per rollout)}} \\
Task & Correct target & Task success \\
\midrule
Cover Blocks & 100.0\% & 88.0\% \\
Pick the Unhidden Block & \mbox{96.0\%} & \mbox{96.0\%} \\
Pick Objects in Order & 100.0\% & 100.0\% \\
\midrule
\multicolumn{3}{@{}l}{\textit{B. Visual-only history swap (per pair)}} \\
\multicolumn{2}{@{}l}{Pair-level outcome} & Rate \\
\midrule
\multicolumn{2}{@{}l}{Both rollouts select the correct target} & 94.0\% \\
\multicolumn{2}{@{}l}{Both rollouts complete the task} & 86.0\% \\
\multicolumn{2}{@{}l}{Correct target switch} & 92.0\% \\
\bottomrule
\end{tabular*}
\end{table}

\subsection{Behavioral Reliance: Closed-Loop Interventions}
\label{sec:funnel}
Offline history replacement changes predicted actions by 0.754 RMS over 16 Cover scenes. In closed loop, the learned policy takes over after an expert observation prefix. With current inputs and instructions matched, full-history swaps vary past images and proprioception across 50 pairs per task. Panel A of \cref{tab:counterfactual} reports target accuracy and task success separately.

The visual-only swap fixes current inputs and the full robot-state history (\cref{tab:counterfactual}, B). Of 50 pairs, 47 select both targets correctly, 43 complete both tasks, and 46 switch targets as specified by the two histories, demonstrating closed-loop reliance on past images.

\raggedbottom
\section{Conclusion}
\enlargethispage{2\baselineskip}
\label{sec:conclusion}
Effective memory in VLA policies requires historical evidence to remain accessible, decodable, and influential in action selection. \ours{} addresses dual sparsity through visual--motion selection at eviction, representation-preserving adaptation, and masked past-event reconstruction. Controlled ablations and representation diagnostics support the benefits of evidence retention and historical readout, while closed-loop interventions establish a causal influence of visual history on target selection with current inputs and proprioceptive history fixed. More broadly, our findings suggest that designing effective embodied memory requires looking beyond storage capacity: under training regimes dominated by current-view actions, jointly addressing evidence selection, representation readout, and historical supervision provides a practical design principle for long-horizon policies that use past experience.

\clearpage
\section*{LLM Usage Statement}
We used OpenAI ChatGPT (GPT) to obtain reviewer-style feedback on the manuscript. We also used AI tools to refine the authors' writing, related work and citations, figures, and the presentation of research ideas and conclusions. The authors reviewed AI-generated contributions to the code and experimental work and take full responsibility for all submitted content.

{
    \small
    \bibliographystyle{ieeenat_fullname}
    \bibliography{main}

}

\end{document}